\documentclass[conference]{IEEEtran}
\usepackage{cite}
\usepackage{amsmath,amssymb,amsfonts}
\usepackage{algorithmic}
\usepackage{graphicx}
\usepackage{textcomp}
\usepackage{xcolor}
\usepackage{booktabs}
\usepackage{array}
\usepackage{tikz}
\usepackage{url}
\definecolor{dataorange}{HTML}{EB6834}

\usepackage{amsthm}
\def\BibTeX{{\rm B\kern-.05em{\sc i\kern-.025em b}\kern-.08em
    T\kern-.1667em\lower.7ex\hbox{E}\kern-.125emX}}

\theoremstyle{plain}
\newtheorem{theorem}{Theorem}
\newtheorem{proposition}[theorem]{Proposition}
\newtheorem{lemma}[theorem]{Lemma}
\newtheorem{corollary}[theorem]{Corollary}
\theoremstyle{definition}
\newtheorem{definition}[theorem]{Definition}
\newtheorem{example}[theorem]{Example}
\newtheorem{construction}[theorem]{Construction}
\theoremstyle{remark}
\newtheorem{remark}[theorem]{Remark}

\newcommand{\cF}{\mathcal{F}}
\newcommand{\cY}{\mathcal{Y}}
\newcommand{\cU}{\mathcal{U}}
\newcommand{\sX}{\mathsf{X}}
\newcommand{\sB}{\mathsf{B}}
\newcommand{\R}{\mathbb{R}}
\newcommand{\T}{\mathbb{T}}
\newcommand{\norm}[1]{\lVert#1\rVert}
\newcommand{\inner}[2]{\langle#1,#2\rangle}
\newcommand{\restr}{\trianglelefteq}
\newcommand{\spec}{\operatorname{sp}}
\newcommand{\conv}{\operatorname{conv}}
\newcommand{\ran}{\operatorname{ran}}
\newcommand{\vecr}{\operatorname{vec}_{\mathrm r}}
\newcommand{\HS}{\mathrm{HS}}
\newcommand{\one}{\mathbf{1}}

\begin{document}

\title{Hilbert Sheaf Scattering Transform}

\author{\IEEEauthorblockN{Kartik Tandon}
\IEEEauthorblockA{\textit{Department of Mathematics} \\
\textit{University of Pennsylvania}\\
ktandon@sas.upenn.edu}
\and
\IEEEauthorblockN{Claudio Battiloro}
\IEEEauthorblockA{\textit{Department of Biostatistics} \\
\textit{Data Science Institute} \\
\textit{Department of Computer Science} \\
\textit{Brown University}\\
claudio\_battiloro@brown.edu}
}

\maketitle

\begin{abstract}

Scattering transforms are a non-trainable convolutional architecture that exploit the multi-resolution property of wavelets to allow for far greater generality than Fourier-based transforms. We extend the theory of such transforms to the setting of cellular sheaves of Hilbert spaces. Filters are constructed as functions on the joint spectrum of a commuting pair formed by a sheaf operator, such as a sheaf Laplacian, and a stalkwise operator given by a self-adjoint sheaf endomorphism. A stalkwise modulus and linear readout is then applied to the filtered signal, and such layers may then be cascaded. We then consider a principled approach to discretization via stalk truncation. Our framework further recovers separable and joint spatio-temporal graph scattering transforms, including the separable one built on lazy-random-walk wavelets, as special cases. Finally, we experimentally instantiate our framework, validating our theoretical error decay rates as well as establishing that the transforms being introduced better preserve spatiotemporal geometry in comparison to previously considered transforms in a synthetic example. 
Altogether, Hilbert sheaf scattering transforms (HSSTs) represent a principled approach to processing network signals with values in Hilbert spaces. 
\end{abstract}


\vspace{-.3cm}\section{Introduction}\vspace{-.1cm}

\begin{figure*}[t]\centering
\begin{tikzpicture}[x=1cm,y=1cm,font=\footnotesize]
\foreach \px in {0,6.15,12.3} \draw[thin,rounded corners=3pt] (\px,0) rectangle ++(5.5,4);
\foreach \px in {5.5,11.65} \draw[-latex,thick] (\px+0.1,2) -- ++(0.45,0);
\foreach \px/\num in {0/1,6.15/2,12.3/3} \node[draw,circle,inner sep=1pt] at (\px+0.3,3.68) {\num};
\node[font=\small,anchor=west] at (0.55,3.68) {Sensors on a sheaf (Section~\ref{sec:sheaves})};
\node at (2.75,3.12) {each stalk is a whole recording};
\draw[very thick] (0.8,1.55) -- (2.6,1.55);
\draw[semithick] (2.6,1.55) -- (4.15,2.3) -- (4.15,0.95) -- cycle;
\foreach \sx/\sy/\shift in {0.8/1.55/0,2.6/1.55/0.14,4.15/2.3/0.28,4.15/0.95/0.42} \fill (\sx,\sy) circle (2pt);
\foreach \cx/\cy/\shift in {0.8/2.3/0,2.6/2.3/0.14,4.9/2.3/0.28,4.9/0.95/0.42}
  \draw[draw=dataorange,semithick,smooth,samples=41,domain=0:1] plot ({\cx-0.5+\x},{\cy+0.17*(sin(360*(\x-\shift))+0.45*sin(720*(\x-\shift)+60))});
\node[below] at (0.8,1.5) {$v$};
\node[below] at (2.6,1.5) {$w$};
\node[above] at (4.15,2.35) {$u$};
\node[below] at (4.15,0.9) {$z$};
\foreach \cy in {1.03,0.75} \draw[draw=dataorange,semithick,smooth,samples=41,domain=0:1] plot ({0.75+1.15*\x},{\cy+0.09*(sin(360*\x)+0.45*sin(720*\x+60))});
\foreach \gx in {1.07,1.64} \draw[very thin,dashed] (\gx,0.62) -- (\gx,1.2);
\node[anchor=west] at (0.25,0.32) {lined up after delays $\eta_v,\eta_w$};
\node[font=\small,anchor=west] at (6.7,3.68) {Scattering transform (Section~\ref{sec:scattering})};
\foreach \ty in {2.85,1.75} {
  \draw[-latex] (6.98,2.3) -- (7.86,\ty);
  \foreach \gy in {0.27,-0.27} \draw[-latex] (8.04,\ty) -- (8.98,\ty+\gy);
  \foreach \gy in {0.27,-0.27} \fill[fill=dataorange] (9.07,\ty+\gy) circle (2pt);
  \fill[fill=dataorange] (7.95,\ty) circle (2pt);
}
\fill[fill=dataorange] (6.89,2.3) circle (2pt);
\node[left] at (6.81,2.3) {$x$};
\draw[very thin,dashed,rounded corners=3pt] (6.33,1.3) rectangle (9.3,3.3);
\draw[-latex,dashed] (9.3,2.3) -- node[above] {average} (10.35,2.3);
\foreach \fy in {0,...,6} \fill[fill=dataorange] (10.5,1.69+0.2*\fy) rectangle ++(0.13,0.13);
\node at (10.57,1.39) {features};
\node at (8.9,0.75) {\small $U[(p,j)]x=\bigl|f_j(S,T)\,U[p]x\bigr|$};
\node at (8.9,0.28) {$S$ across sensors, $T$ in time};
\node[font=\small,anchor=west] at (12.85,3.68) {Truncation (Sections~\ref{sec:discretization}--\ref{sec:stgst})};
\foreach \py/\dd in {2.86/4,2.0/16} {
  \node[left] at (13.4,\py) {$d=\dd$};
  \draw[draw=dataorange,very thin,smooth,samples=61,domain=0:1] plot ({13.45+4.0*\x},{\py+0.26*(sin(360*\x)+0.45*sin(720*\x+60))});
  \foreach \bin in {1,...,\dd} \draw[draw=dataorange,thick] ({13.45+4.0*(\bin-1)/\dd},{\py+0.26*((cos(360*(\bin-1)/\dd)-cos(360*\bin/\dd))*\dd/(2*pi)+0.45*(cos(720*(\bin-1)/\dd+60)-cos(720*\bin/\dd+60))*\dd/(4*pi))}) -- ++(4.0/\dd,0);
}
\node at (15.05,1.3) {\small $e_p(x)\le C_\ell\,\norm{x}/d$ for $|p|=\ell\ge1$};
\node[text width=5.2cm,align=flush center,anchor=south] at (15.05,0.1) {if the filters vanish at $\mu=0$ (fine time scales) and are Lipschitz in $\mu$ (Theorem~\ref{thm:compact})};
\end{tikzpicture}
\caption{The framework on the running example, with the data in orange; panel 3 averages each realigned recording over $d$ bins. With space-time pooling and the shift that $T$ induces on the bins, ST-GST on $m$ bin averages is the truncated transform with $d=m$ (Corollary~\ref{cor:ct}(a)).}\label{fig:overview}
\end{figure*}
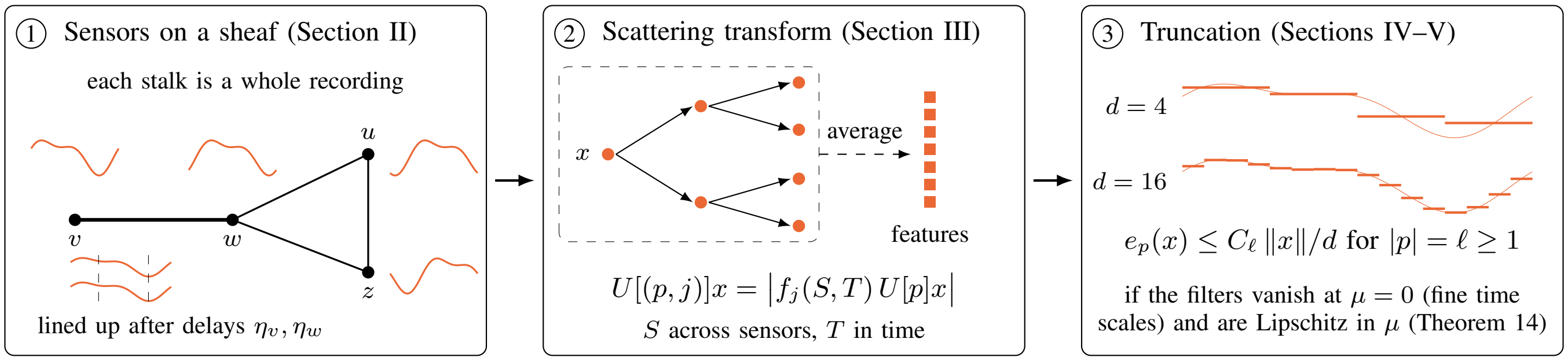

Scattering transforms cascade fixed wavelet filters with a modulus nonlinearity to produce stable, untrained representations~\cite{mallat2012group,bruna2013invariant}. Graph scattering transforms build the wavelets as spectral functions of a graph shift operator~\cite{gama2019stability,gama2019diffusion,gao2019geometric}. Many network signals are not scalar: a sensor records a time series, a vertex carries a function or a distribution, and neighboring measurements may be expressed in frames related by a transformation. Cellular sheaves~\cite{shepard1985cellular,curry2014sheaves,hansen2019toward} model such data by attaching a vector space to every cell of a complex and a linear restriction map to every incidence. Their Laplacians generalize graph Laplacians~\cite{hansen2019toward} and underlie sheaf neural networks~\cite{hansen2020sheaf}. Gould~\cite{gould2025cellular} then develops cellular sheaves whose stalks are Hilbert spaces, which accommodates infinite-dimensional signals such as functions of time. A network of sensors that record time series serves as our running example (Fig.~\ref{fig:overview}). In this work, our focus is on extending the theory of scattering transforms to this setting of cellular sheaves of Hilbert spaces (\emph{Hilbert sheaves} for short). We develop our theory in the generality of Hilbert sheaves on cellular complexes of any dimension, though our focus is on the graph case in practice. Even in the graph case, Hilbert space-valued data may be infinite-dimensional and thus non-implementable. As such, we carefully consider the question of discretization, proving various convergence guarantees from the finite-dimensional setting to the infinite-dimensional case under appropriate assumptions. Lastly, we then consider these discretized Hilbert sheaf scattering transforms (HSSTs) in practice, showing that these transforms allow us to compare spatio-temporal graph scattering across sampling rates, and that their truncation errors stay within our theoretical bounds. 

\noindent\emph{Organization.}
\begin{itemize}
\item \emph{Cellular Sheaves of Hilbert Spaces}  (Section~\ref{sec:sheaves}): We introduce the basic definitions of Hilbert sheaves and their Laplacians. 
\item \emph{Scattering on Hilbert Sheaves} (Section~\ref{sec:scattering}): We define filters on the joint spectrum of a sheaf operator and a stalkwise sheaf endomorphism to develop a general notion of scattering transforms in this setting. We further consider frame bounds, non-expansiveness (Theorem~\ref{thm:frames}), and equivariance under unitary sheaf isomorphisms (Theorem~\ref{thm:equiv}) for these transforms in the appendix.
\item \emph{Discretization by Stalk Truncation} (Section~\ref{sec:discretization}): Here we develop the theory of stalk truncations, whose degree-zero instances are finite-dimensional cellular subsheaves (Proposition~\ref{prop:subsheaf}). We establish convergence in four regimes (Theorems~\ref{thm:pointwise}--\ref{thm:smooth}).
\item \emph{Applications to Spatio-Temporal Graphs} (Section~\ref{sec:stgst}): We first note that the separable and joint ST-GST~\cite{pan2021spatio} and its lazy-random-walk variant can be recovered as special cases (Theorems~\ref{thm:stgst} and~\ref{thm:lazy} in the appendix) of our framework. We then numerically verify our theoretical truncation errors in a series of synthetic experiments, and further experimentally compare sheaf-level transforms to purely graph and spatiotemporal graph-level transforms.
\end{itemize}
\section{Cellular Sheaves of Hilbert Spaces}\label{sec:sheaves}

Let $\sX$ be a finite regular cell complex. Write $\sigma\restr\tau$ when $\sigma$ is a face of $\tau$, and fix incidence numbers $[\sigma:\tau]\in\{0,\pm1\}$, nonzero exactly when $\sigma\restr\tau$ and $\dim\tau=\dim\sigma+1$, with $\sum_\tau[\sigma:\tau][\tau:\rho]=0$ whenever $\dim\rho=\dim\sigma+2$. A graph is a one-dimensional complex; each edge $e$ has two distinct vertices $v,w$, and $[v:e]=-[w:e]$.

\begin{definition}[Hilbert Sheaf~\cite{gould2025cellular}]\label{def:sheaf}
A \emph{cellular sheaf of Hilbert spaces} $\cF$ on $\sX$ assigns a separable real Hilbert space $\cF(\sigma)$, the \emph{stalk}, to each cell, and a bounded linear \emph{restriction map} $\cF_{\sigma\restr\tau}:\cF(\sigma)\to\cF(\tau)$ to each face relation, such that $\cF_{\sigma\restr\sigma}=I$ and $\cF_{\sigma\restr\rho}=\cF_{\tau\restr\rho}\cF_{\sigma\restr\tau}$ whenever $\sigma\restr\tau\restr\rho$.
\end{definition}

As recently made precise by~\cite{tandon2026consistent}, we may intuitively view a Hilbert sheaf as a principled discretization of a Hilbert bundle, in the case that our underlying graph is sampled from a Riemannian manifold $\mathcal{M}$. Further, recall that the usual Fourier transform generalizes to such an $\mathcal{M}$ as convolution with the Laplacian $\Delta_\mathcal{M}$. Following~\cite{gould2025cellular}, an analogous operator in our setting may be constructed as follows.

\begin{definition}[Cochains and Laplacians]\label{def:laplacians}
The space of $k$-cochains is the Hilbert space $C^k:=\bigoplus_{\dim\sigma=k}\cF(\sigma)$. The \emph{coboundary} $\delta^k:C^k\to C^{k+1}$ is
\begin{equation*}
(\delta^kx)_\tau=\textstyle\sum_{\sigma}[\sigma:\tau]\,\cF_{\sigma\restr\tau}x_\sigma,
\end{equation*}
and the \emph{sheaf Laplacian} is $\Delta^k:=(\delta^k)^*\delta^k+\delta^{k-1}(\delta^{k-1})^*$, with $\delta^{-1}:=0$. On vertex cochains, with $w$ the other endpoint of $e$,
\begin{equation}\label{eq:lap0}
(\Delta^0x)_v=\textstyle\sum_{e\ni v}\cF_{v\restr e}^*\big(\cF_{v\restr e}x_v-\cF_{w\restr e}x_w\big).
\end{equation}
The \emph{degree operator} $D^0$ is block diagonal with blocks $\sum_{e\ni v}\cF_{v\restr e}^*\cF_{v\restr e}$, and the \emph{adjacency} is $W^0:=D^0-\Delta^0$.
\end{definition}

The coboundary measures, on each edge, the disagreement of its two endpoints after both signals are carried to the edge, so $\Delta^0x=0$ exactly when neighbors agree, since $\inner{\Delta^0x}{x}=\norm{\delta^0x}^2$.


\begin{example}[Weighted Graph via Constant Sheaf]\label{ex:weights}
Let $G$ be a graph with weights $a_e\ge0$, adjacency matrix $A$, degree matrix $D$, and Laplacian $L=D-A$, and let $\mathcal K$ be a Hilbert space. The constant sheaf with all stalks $\mathcal K$ and $\cF_{v\restr e}=\sqrt{a_e}\,I$ has $\Delta^0=L\otimes I$, $D^0=D\otimes I$, and $W^0=A\otimes I$ on $C^0\cong\R^N\otimes\mathcal K$. If all degrees are positive and $\cF_{v\restr e}=\sqrt{a_e/d_v}\,I$, then $\Delta^0=L_{\mathrm{sym}}\otimes I$ with $L_{\mathrm{sym}}=I-D^{-1/2}AD^{-1/2}$.
\end{example}

\begin{definition}[Isomorphisms and endomorphisms]\label{def:morphisms}
An \emph{isomorphism} $\Theta:(\sX,\cF)\to(\sX',\cF')$ consists of a bijection $\pi$ of cells preserving dimension, face relations, and incidence numbers, together with unitaries $\Theta_\sigma:\cF(\sigma)\to\cF'(\pi\sigma)$ such that $\cF'_{\pi\sigma\restr\pi\tau}\Theta_\sigma=\Theta_\tau\cF_{\sigma\restr\tau}$. It induces $\Theta^k:C^k(\cF)\to C^k(\cF')$, $(\Theta^kx)_{\pi\sigma}=\Theta_\sigma x_\sigma$. A \emph{gauge transformation} is an isomorphism with $\pi=\mathrm{id}$. A \emph{self-adjoint endomorphism} is a family of bounded self-adjoint $T_\sigma$ on $\cF(\sigma)$ with $\cF_{\sigma\restr\tau}T_\sigma=T_\tau\cF_{\sigma\restr\tau}$; it induces $T^k:=\bigoplus_{\dim\sigma=k}T_\sigma$ on $C^k$.
\end{definition}

\begin{example}[Sensors with clock offsets]\label{ex:sensors}
Let $N$ sensors on a graph record periodic time series $x_v\in L^2(\T)$, where $\T=\R/\mathbb Z$ is one period. With all stalks $L^2(\T)$ and $\cF_{v\restr e}=\sqrt{a_e}\,I$, Example~\ref{ex:weights} gives $\Delta^0=L\otimes I$, which compares $x_v(\theta)$ with $x_w(\theta)$ at each time and so encodes clock offset as disagreement. If the clock of each sensor $v$ is offset by $\eta_v$, let every restriction map at $v$ delay by $\eta_v$. Then $\delta^0x=0$ on $e=\{v,w\}$ exactly when $x_v(\cdot-\eta_v)=x_w(\cdot-\eta_w)$, i.e., when the recordings agree once the offsets are removed, which no graph shift applied at each time to the recordings as they are can express. This sheaf is gauge-equivalent to the constant one, so, for $S$ built from $\Delta^0$ and $T$ a convolution in time, its transform is that of the realigned recordings (Theorem~\ref{thm:equiv} in the appendix). 
\end{example}

\section{Scattering on Hilbert Sheaves}\label{sec:scattering}

In the setting of Hilbert sheaves, we wish to consider pairs of commuting operators to build our filters rather than a single graph operator. Intuitively, this allows us to incorporate both a shift operator (such as the graph or sheaf Laplacian) and a stalkwise-operator on the level of Hilbert spaces. In the constant sheaf case, this may be understood as allowing our filters to act on both the underlying spatial structure of the graph as well as the stalkwise-temporal structure of signals. A key difference in allowing for potentially unbounded operators in the infinite-dimensional setting is that convolutional operators cannot be defined via eigenvalue-by-eigenvalue filtering, as we may not have access to a discrete spectrum as guaranteed by the usual spectral theorem. Instead, we may appeal to the Borel functional calculus, which exploits the more general notion of a spectral measure. Towards this, first note that for commuting bounded self-adjoint operators $S,T$ on a separable Hilbert space, there is a unique projection-valued measure $\mathsf E$ on $\R^2$, supported on the joint spectrum $\spec(S,T)\subseteq\spec(S)\times\spec(T)$, with $S=\int\lambda\,d\mathsf E$ and $T=\int\mu\,d\mathsf E$~\cite{schmudgen2012unbounded}. For bounded Borel $f:\R^2\to\R$, set $f(S,T):=\int f\,d\mathsf E$. Then $\norm{f(S,T)x}^2=\int|f|^2\,d\mathsf E_x$, and $f(\lambda,\mu)=h(\lambda)g(\mu)$ gives $f(S,T)=h(S)g(T)$. Write $K_S:=\conv(\spec(S)\cup\{0\})$. In Example~\ref{ex:sensors} with the maps $\sqrt{a_e/d_v}\,I$, $S=I-\tfrac12\Delta^0$ is the symmetrized lazy random walk $\tilde P_s\otimes I$ of Theorem~\ref{thm:lazy} in the appendix, and $T=I\otimes C$, for convolution with a heat kernel, smooths each recording. Then $f(\lambda,\mu)$ is a joint frequency response: $\lambda$ near $1$ means that $x_v/\sqrt{d_v}$ varies slowly across sensors, and $\mu$ near $1$ that each recording varies slowly in time.

\begin{definition}[Shift pair]\label{def:pair}
Fix a degree $k$. A \emph{shift pair} on $C^k$ is a pair $(S,T)$ of commuting operators, where $S$ is bounded and self-adjoint and $T=T^k$ is induced by a self-adjoint endomorphism.
\end{definition}

By Proposition~\ref{prop:morphisms}, every $T^k$ commutes with $\Delta^k$, and $T^0$ also commutes with $D^0$, $W^0$, and their polynomials. These are the typical choices of $S$ and in general, $S$ should be understood as the sheaf-theoretic analog of the graph shift operators (GSO) considered in~\cite{gao2019geometric}.

\begin{definition}[Filter bank]\label{def:bank}
Let $Q:=K_S\times K_T$. A \emph{filter bank} is a countable family $\{f_j\}_{j\in J}$ of continuous functions $f_j:Q\to\R$. It has \emph{frame bounds} $0\le A\le B$ on $\Omega\subseteq Q$ if $A^2\le\sum_j|f_j|^2\le B^2$ on $\Omega$, and it is \emph{tight} on $\Omega$ if $A=B=1$. It is \emph{separable} if $f_j(\lambda,\mu)=h_j(\lambda)g_j(\mu)$.
\end{definition}

For example in~\cite{gama2019diffusion}, the diffusion wavelets $1-\lambda$, $\lambda-\lambda^2$, $\lambda^2-\lambda^4$, $\lambda^4$ split $[0,1]$ into bands of scales. Since their squares sum to at most one, the bank has $B=1$ and filtering does not increase energy. Section~\ref{sec:numerics} employs these as the spatial component of its filter bank.

\begin{definition}[Stalkwise modulus]\label{def:modulus}
A \emph{stalkwise modulus} is $\varrho=\bigoplus_\sigma\varrho_\sigma$ with $\varrho_\sigma:\cF(\sigma)\to\cF(\sigma)$ such that (N1) $\varrho_\sigma(0)=0$ and $\varrho_\sigma$ is $1$-Lipschitz. It is \emph{norm-preserving} if (N2) $\norm{\varrho_\sigma(a)}=\norm{a}$. 
\end{definition}

Examples are the \emph{frame modulus} $|a|_{\sB}:=\sum_i|\inner{a}{b_i}|\,b_i$ for an orthonormal basis $\sB=\{b_i\}$, and the \emph{pointwise modulus} $(\varrho a)(\theta)=|a(\theta)|$ on $L^2$ stalks; both satisfy (N1) and (N2). Our stalkwise modulus may be understood as allowing for more general non-linearities in our scattering transforms than those initially considered in~\cite{mallat2012group}, based on the complex norm.


\begin{definition}[\textbf{Hilbert sheaf scattering transform (HSST)}]\label{def:transform}
Given a shift pair $(S,T)$ on $C^k$, a filter bank $\{f_j\}_{j\in J}$, a stalkwise modulus $\varrho$, and a bounded linear readout $R:C^k\to\cY$ into a Hilbert space $\cY$, a \emph{path} is a finite sequence $p=(j_1,\dots,j_\ell)\in J^\ell$ with $|p|=\ell$. Then for \emph{propagators}
\begin{equation*}
U[\emptyset]x=x,\qquad U[(p,j)]x=\varrho\big(f_j(S,T)\,U[p]x\big),
\end{equation*}
the \emph{scattering coefficients} are $\phi[p](x):=R\,U[p]x$, and the depth-$L$ \emph{scattering transform} is $\Phi_L(x):=(\phi[p](x))_{|p|<L}$.
\end{definition}

The transform filters with every $f_j$, takes the modulus and repeats. A path $p$ lists the filters applied, and $\Phi_L$, which collects the paths shorter than $L$, is a network with $L-1$ layers whose filters are fixed rather than learned. For $k=0$, stalks $\R$, $T=0$, and $S$ a graph shift operator realized as in Example~\ref{ex:weights}, Definition~\ref{def:transform} recovers the graph scattering transform~\cite{gama2019stability}. In the setting of Example~\ref{ex:sensors}, $R$ averages over sensors and time.


\section{Discretization by Stalk Truncation}\label{sec:discretization}

Hilbert sheaves and consequent HSSTs allow us to process signals valued in potentially infinite-dimensional Hilbert spaces. In practice, however, we can only computationally implement transforms on finite-dimensional cellular sheaves. As such, we consider the following principled approach to discretization, building on the methodology considered in~\cite{tandon2026consistent}.

\begin{definition}[Stalk truncation]\label{def:truncation}
For each $k$-cell $\sigma$, let $P_{\sigma,d}$ be finite-rank orthogonal projections on $\cF(\sigma)$ with $P_{\sigma,d}\to I$ strongly as $d\to\infty$. Put $P_d:=\bigoplus_\sigma P_{\sigma,d}$, $H_d:=\ran P_d$, $\hat S_d:=P_dSP_d$, and $\hat T_d:=P_dTP_d$, and let $S_d,T_d$ be their restrictions to $H_d$. The truncation is \emph{compatible} with $\varrho$ if
\begin{equation*}
\text{(M)}\qquad\varrho(H_d)\subseteq H_d\quad\text{for all }d.
\end{equation*}
The \emph{truncated transform} $\Phi_{L,d}$ is Definition~\ref{def:transform} on $H_d$ with the pair $(S_d,T_d)$, the same bank, $\varrho|_{H_d}$, and $R|_{H_d}$, evaluated at $P_dx$; its propagators are $U_d[p]$. If $S_d$ and $T_d$ need not commute, the bank is required to be separable and $f_j(S_d,T_d):=h_j(S_d)g_j(T_d)$.
\end{definition}

Since $\spec(S_d)\subseteq K_S$ and $\spec(T_d)\subseteq K_T$, the bank is defined on the truncated spectra. In an orthonormal basis of each $\ran P_{\sigma,d}$, the truncated transform is a matrix computation, and thus practically implementable. Condition (M) holds in two cases of interest. First, for the frame modulus in a basis $\sB_\sigma$ when $P_{\sigma,d}$ projects onto the first $d$ elements of $\sB_\sigma$. Second, for the pointwise modulus when $P_{\sigma,d}$ averages over the cells of a finite partition. In both cases, $\varrho|_{H_d}$ is the entrywise absolute value of coordinates. In Example~\ref{ex:sensors}, with the pointwise modulus and averages over $d$ equal time bins, we are in the second case. We write a signal as the matrix $X\in\R^{N\times d}$ of its bin averages, one row per sensor. Then $S_d$ acts as $X\mapsto\tilde P_sX$ and $T_d$ as $X\mapsto XS_t^{(d)}$, where $S_t^{(d)}$ is the symmetric circulant matrix that $C$ induces on the bins (Lemma~\ref{lem:bins}). For a separable bank, $U_d[p]P_dx$ is the matrix $Z_p$ with $Z_\emptyset=X$ and $Z_{(p,j)}=|h_j(\tilde P_s)\,Z_p\,g_j(S_t^{(d)})|$ entrywise, and the coefficient of $p$ is the mean entry of $Z_p$. We form $h_j(\tilde P_s)$ by diagonalizing $\tilde P_s$ and apply $g_j(S_t^{(d)})$ to each row with the FFT, so a filter costs $O(N^2d+Nd\log d)$.

\begin{proposition}[Truncations are cellular sheaves]\label{prop:subsheaf}
Let $k=0$, $V_v:=\ran P_{v,d}$, and $\cF_d(\sigma):=\sum_{v\restr\sigma}\cF_{v\restr\sigma}(V_v)$, with restriction maps restricted from $\cF$. Then $\cF_d$ is a subsheaf of $\cF$ with finite-dimensional stalks, $\dim\cF_d(\sigma)\le\sum_{v\restr\sigma}\operatorname{rank}P_{v,d}$, and $C^0(\cF_d)=H_d$. Moreover, $\Delta^0_{\cF_d}$, $D^0_{\cF_d}$, and $W^0_{\cF_d}$ are the restrictions to $H_d$ of $\Delta^0_\cF$, $D^0_\cF$, and $W^0_\cF$. Hence, under (M) and for $S$ in the span of $\{\Delta^0,D^0,W^0,I\}$, the truncated transform is a scattering transform on the finite-dimensional cellular sheaf $\cF_d$ if $P_d$ commutes with $T$ or if  $\cF_{v\restr\sigma}(V_v^\perp)\perp\cF_d(\sigma)$ for all $v\restr\sigma$.
\end{proposition}

We measure errors by $e_p(x):=\norm{U_d[p]P_dx-U[p]x}$. As $d$ grows, the error tends to zero pointwise (Theorem~\ref{thm:pointwise}) and is at most $B^\ell$ times the norm of the discarded subspace when the truncation is aligned with $S$, $T$ and the modulus (Theorem~\ref{thm:adapted}). Further, we have more precise control over the decay of this error in the case that either our stalk operators are presumed to be Hilbert--Schmidt (Theorem~\ref{thm:compact}) or our signal is presumed to be smooth (Theorem~\ref{thm:smooth}).


\begin{theorem}[Pointwise convergence]\label{thm:pointwise}
Assume (M) and an upper frame bound $B$ on $Q$ (for separable banks, upper frame bounds on $K_S$ and $K_T$ as in Theorem~\ref{thm:frames}(b), whose product is $B$).
\begin{enumerate}[\setlength{\IEEElabelindent}{0pt}]
\item[(a)] $e_p(x)\to0$ for every $x$ and every path $p$.
\item[(b)] If $J$ is finite, $\Phi_{L,d}(P_dx)\to\Phi_L(x)$ uniformly on norm-compact sets of inputs.
\item[(c)] If (N2) holds and the bank is tight on $Q$ and, when $S_d$ and $T_d$ need not commute, a product $\{h_{j_1}\otimes g_{j_2}\}$, then $\Phi_{L,d}(P_dx)\to\Phi_L(x)$ for every $x$, also for countable $J$.
\end{enumerate}
\end{theorem}

\begin{theorem}[Adapted bases]\label{thm:adapted}
Suppose $P_d$ commutes with $S$ and $T$ for every $d$, and $\varrho$ splits along the truncation: $\varrho(H_d)\subseteq H_d$, $\varrho(H_d^\perp)\subseteq H_d^\perp$, and $\varrho(a)=\varrho(P_da)+\varrho((I-P_d)a)$. If the bank has upper frame bound $B$ on $\spec(S,T)$, then for every $\ell$,
\begin{equation*}
\textstyle\sum_{|p|=\ell}e_p(x)^2\le B^{2\ell}\norm{(I-P_d)x}^2,
\end{equation*}
and $\norm{\Phi_{L,d}(P_dx)-\Phi_L(x)}\le\norm{R}\big(\sum_{\ell<L}B^{2\ell}\big)^{1/2}\norm{(I-P_d)x}$.
\end{theorem}

The splitting holds for the frame modulus in a basis $\sB_\sigma$ whenever each $P_{\sigma,d}$ projects onto the span of a subset of $\sB_\sigma$.

\begin{theorem}[Hilbert--Schmidt stalk operators]\label{thm:compact}
Assume (M) and the following:
\begin{enumerate}[\setlength{\IEEElabelindent}{0pt}]
\item[(i)] $T$ is Hilbert--Schmidt;
\item[(ii)] $S$ has finite spectrum and commutes with $P_d$ for every $d$;
\item[(iii)] $f_j(\lambda,0)=0$ for $\lambda\in K_S$, and $\mu\mapsto f_j(\lambda,\mu)$ is $L_j$-Lipschitz on $K_T$ for every $\lambda\in\spec(S)$, with $\Lambda:=(\sum_jL_j^2)^{1/2}<\infty$;
\item[(iv)] the bank has upper frame bound $B$ on $\spec(S)\times K_T$.
\end{enumerate}
Let $\tau_d:=\norm{(I-P_d)T}_\HS$, which tends to $0$. Then for all $x$ and every $\ell\ge1$,
\begin{equation*}
\Big(\textstyle\sum_{|p|=\ell}e_p(x)^2\Big)^{1/2}\le\sqrt2\,\ell\,B^{\ell-1}\,\Lambda\,\tau_d\,\norm{x}.
\end{equation*}
\end{theorem}

Thus coefficients of every order $\ell\ge1$ converge uniformly over bounded sets, at the rate of the Hilbert--Schmidt tail of the stalk operator. Covariance operators of square-integrable random signals~\cite{battiloro2025covariance} and smoothing convolution operators are examples of such $T$. In Example~\ref{ex:sensors} with bin averaging and $T=I\otimes C$ for an even kernel $\omega$ with square-integrable derivative $\omega'$, $\tau_d\le\sqrt N\norm{\omega'}/(\pi d)$ (Lemma~\ref{lem:bins} in the appendix), so these errors are at most a constant times $1/d$. Condition (iii) makes the filters vanish at $\mu=0$, on the fine temporal scales that $T$ suppresses and the truncation discards. A filter that passes them turns the discarded part of an input into an error of comparable size (Fig.~\ref{fig:truncation}(a)).

\begin{theorem}[Smooth inputs]\label{thm:smooth}
\looseness=-1 Let $\mathcal X\subseteq C^k$ be a subspace with a norm $\norm{\cdot}_{\mathcal X}\ge\norm{\cdot}$, and let $\varepsilon_d\to0$ and $M_{\mathcal X}\ge0$ be such that:
\begin{enumerate}[\setlength{\IEEElabelindent}{0pt}]
\item[(a)] $\norm{(I-P_d)y}\le\varepsilon_d\norm{y}_{\mathcal X}$;
\item[(b)] $S$ and $T$ map $\mathcal X$ into itself with $\norm{Sy}_{\mathcal X},\norm{Ty}_{\mathcal X}\le M_{\mathcal X}\norm{y}_{\mathcal X}$;
\item[(c)] $\varrho(\mathcal X)\subseteq\mathcal X$ and $\norm{\varrho(y)}_{\mathcal X}\le\norm{y}_{\mathcal X}$.
\end{enumerate}
Assume (M) and a separable bank $f_j=h_j\otimes g_j$ with polynomial $h_j,g_j$. For a polynomial $q=\sum_kc_k\lambda^k$, let $\bar q:=\sum_k|c_k|M_{\mathcal X}^k$ and $a(q):=\sum_k|c_k|\,k\,(M_{\mathcal X}+M_0)\bar M^{k-1}$, where $M_0:=\max(\norm{S},\norm{T})$ and $\bar M:=\max(M_0,M_{\mathcal X})$. Set
\begin{align*}
\beta_j&:=\textstyle\sup_{K_S}|h_j|\,\sup_{K_T}|g_j|,\qquad m_j:=\bar h_j\,\bar g_j,\\
a_j&:=\textstyle\sup_{K_S}|h_j|\;a(g_j)+a(h_j)\,\bar g_j.
\end{align*}
Then for $x\in\mathcal X$ and every path $p=(j_1,\dots,j_\ell)$, $e_p(x)\le\varepsilon_d\,\kappa_p\,\norm{x}_{\mathcal X}$, where
\begin{equation*}
\kappa_p:=\prod_{i=1}^\ell\beta_{j_i}+\sum_{i=1}^\ell\Big(\prod_{i'>i}\beta_{j_{i'}}\Big)a_{j_i}\prod_{i'<i}m_{j_{i'}}.
\end{equation*}
\end{theorem}

Two scales satisfy (a)--(c) (Remark~\ref{rem:scales} in the appendix). The first is a weighted sequence space with the frame modulus, where $\varepsilon_d=w_{d+1}^{-s}$. The second is the Sobolev space $H^1$ of time-series stalks with bin averaging and the pointwise modulus, where $\varepsilon_d=1/(\pi d)$.

\section{Applications to Spatio-Temporal Graphs}\label{sec:stgst}\label{sec:numerics}

A natural source of Hilbert sheaves arises from considering spatio-temporal graphs.  Scattering transforms have been previously considered in this setting, for instance as in ST-GST~\cite{pan2021spatio}, which alternate an entrywise modulus with separable filters $X\mapsto H(S_s)\,X\,G(S_t)^\top$ on signals $X\in\R^{N\times m}$, with symmetric spatial and temporal shifts $S_s,S_t$, and pool every tree node by averages over space, time, or both. In our setting, this is recovered as a special case of Definition~\ref{def:transform} on a sheaf with stalks $\R^m$, as are its joint variants and, after a diagonal change of variables, its lazy-random-walk variant (see Theorems~\ref{thm:stgst} and~\ref{thm:lazy} in the appendix for details). Appendix~\ref{app:sampling} compares ST-GST across sampling rates.

\begin{figure}[t]\centering
\includegraphics[width=\columnwidth]{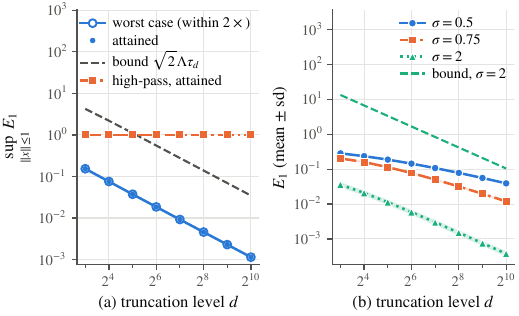}
\caption{Truncation error: (a) worst case; (b) smooth inputs (mean $\pm$ sd).}\label{fig:truncation}
\end{figure}

\begin{figure}[t]\centering
\includegraphics[width=\columnwidth]{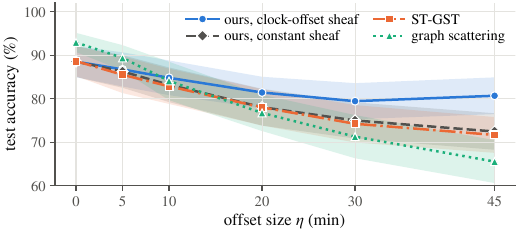}
\caption{Stale-sensor detection under clock offsets (mean $\pm$ sd over $40$ draws).}\label{fig:learning}
\end{figure}

Since our guarantees are worst-case bounds, we may numerically verify how fast the error falls with the number of bins $d$ on a synthetic time series over graphs, and whether this remains within our theoretical bounds. We then experimentally compare our HSSTs to graph and spatiotemporal scattering graph transforms in the setting of Example~\ref{ex:sensors}, where we find the more general HSSTs better preserve the spatio-temporal geometry as clock-offsets increase. 


Our experimental setup for testing our error decay rates consists of drawing $20$ unit-norm inputs, band-limited fields of smoothness $\sigma$ or step events, on random geometric graphs with $N=16$ sensors ($4$ for the worst case). Each recording is stored as its averages over $2^{14}$ bins, so averaging over $d$ bins is exact (Lemma~\ref{lem:bins}). We use depth $3$, $d=8$ to $1024$, and the diffusion wavelets of $\tilde P_s$ times the band-passes $\mu-\mu^2$ and $\mu^2-\mu^4$ of a band-limited heat kernel $C$. We pre-register these design rules, and the results are then replicated on $20$ new inputs. We indeed find that our theoretical bounds hold, and further, the worst case falls at the rate that Theorem~\ref{thm:compact} predicts. The worst first-layer error $E_1$ over unit inputs, which we certify and attain to within $0.2\%$, falls like $1/d$, as that bound does, and stays below $4\%$ of it (Fig.~\ref{fig:truncation}(a)), so only the constant of the bound is loose. Adding the high-pass $1-\mu$ to the bank violates (iii), as it passes the fine scales that the bins discard, and keeps the worst error at $1$; Fig.~\ref{fig:truncation}(b) uses this larger bank, since Theorem~\ref{thm:smooth} does not need (iii). Next, we consider the setting of Theorem~\ref{thm:smooth}, which predicts error should decay faster for a smoother input. 
For $\sigma=2$, $E_1$ falls like $1/d$, and both layers stay below $0.6\%$ of the bound of Theorem~\ref{thm:smooth} (Fig.~\ref{fig:truncation}(b)). For $\sigma=0.5$ and $0.75$ that bound is vacuous on our grid, as it is at least $\sqrt2\norm{x}$, which bounds every error for this bank. Here the part that the bins discard falls more slowly than $1/d$; $E_1$ follows it, and the second layer decays more slowly still, so the registered prediction that both follow it fails, contradicting no result. Finally, we use the clock-offset sheaf of Example~\ref{ex:sensors} to detect windows with stale sensors, which replay their own readings from another day, in synthetic recordings modeled on $30$ sensors of the Intel Berkeley lab~\cite{bodik2004intel} (Appendix~\ref{app:learning}). Each window of $6.6$ hours in $256$ bins appears once intact and once with $3$ stale sensors, each clock offset by up to $\eta$ minutes. We compare our transform on this sheaf, given the offsets, and on the constant sheaf, which differs only in its restriction maps, with ST-GST~\cite{pan2021spatio} and graph scattering~\cite{gama2019diffusion}, all of depth $3$ and followed by the same linear classifier.

\looseness=-1 As the offsets grow, the clock-offset sheaf loses less accuracy than the others (Fig.~\ref{fig:learning}). With no offset the two sheaves coincide, at $88.5\%$, and graph scattering is the most accurate, at $92.9\%$. At $45$ minutes the clock-offset sheaf has lost $7.9$ points, against $16.1$ for the constant sheaf, $17.0$ for ST-GST and $27.4$ for graph scattering, and from $20$ minutes on it is ahead of each other method in at least $30$ of the $40$ draws. The others, not given the offsets, compare neighbors at the same clock reading, where an offset alone makes a sensor seem frozen.

\section{Conclusion}

Scattering transforms on cellular sheaves of Hilbert spaces combine a sheaf operator across stalks with a sheaf endomorphism within them. These transforms lend themselves to a principled discretization via stalk truncations, resulting in finite-dimensional cellular subsheaves, and the truncated transforms converge pointwise, or uniformly in identifiable regimes. We additionally theoretically quantify these discretization error rates in identifiable regimes, and on synthetic time series over graphs, numerically verify that truncation errors stay within our theory's worst-case bounds. Further, sheaf-level scattering transforms recover and generalize graph and spatiotemporal graph-level scattering transforms previously considered in the literature, and experimentally establish that sheaf-level transforms better preserve signal geometry in regimes when sensor data drifts away from initial conditions.   
Altogether, Hilbert sheaf scattering transforms represent an incredibly general approach to non-trainable convolutional architectures for infinite-dimensional data on non-Euclidean domains, built upon robust theoretical foundations.

\appendices

\section{Theoretical Details for Section~\ref{sec:sheaves}}

\begin{proposition}\label{prop:basic}
(i) $\delta^{k+1}\delta^k=0$. (ii) All $\delta^k$ are bounded, and $\Delta^k$, $D^0$, $W^0$ are bounded and self-adjoint, with $\Delta^k\ge0$. (iii) With $d_{\max}:=\max_v\sum_{e\ni v}\norm{\cF_{v\restr e}}^2$, one has $\spec(\Delta^0)\subseteq[0,2d_{\max}]$, $\spec(D^0)\subseteq[0,d_{\max}]$, and $\spec(W^0)\subseteq[-d_{\max},d_{\max}]$.
\end{proposition}

\begin{proof}[Proof of Proposition~\ref{prop:basic}]
(i) By functoriality, $(\delta^{k+1}\delta^kx)_\rho=\sum_\sigma\big(\sum_\tau[\sigma:\tau][\tau:\rho]\big)\cF_{\sigma\restr\rho}x_\sigma=0$, since $[\sigma:\tau][\tau:\rho]\ne0$ only if $\sigma\restr\tau\restr\rho$.
(ii) Each $\delta^k$ is a finite block matrix of bounded operators. $\Delta^k$ has the form $A^*A+BB^*$, and $D^0$ is a block-diagonal sum of terms $F^*F$.
(iii) For $x\in C^0$, $\norm{\delta^0x}^2=\sum_{e=\{v,w\}}\norm{\cF_{v\restr e}x_v-\cF_{w\restr e}x_w}^2\le2\sum_v\sum_{e\ni v}\norm{\cF_{v\restr e}x_v}^2\le2d_{\max}\norm{x}^2$, so $0\le\Delta^0\le2d_{\max}$. Clearly $0\le D^0\le d_{\max}$. Finally, $|\inner{W^0x}{x}|\le\sum_e2\norm{\cF_{v\restr e}x_v}\norm{\cF_{w\restr e}x_w}\le\sum_e\big(\norm{\cF_{v\restr e}x_v}^2+\norm{\cF_{w\restr e}x_w}^2\big)\le d_{\max}\norm{x}^2$, and $W^0$ is self-adjoint.
\end{proof}


\begin{proposition}\label{prop:morphisms}
(i) $\Theta^k$ is unitary and $\Theta^{k+1}\delta^k=\delta'^k\Theta^k$. Hence $\Theta^k\Delta^k=\Delta'^k\Theta^k$, $\Theta^0D^0=D'^0\Theta^0$, and $\Theta^0W^0=W'^0\Theta^0$. (ii) For a self-adjoint endomorphism, $T^{k+1}\delta^k=\delta^kT^k$, and $T^k$ commutes with $\Delta^k$; $T^0$ also commutes with $D^0$ and $W^0$.
\end{proposition}

\begin{proof}[Proof of Proposition~\ref{prop:morphisms}]
(i) $\Theta^k$ is a direct sum of unitaries reindexed by $\pi$. Using preservation of incidence numbers and the intertwining relation,
\begin{equation*}
(\delta'\Theta x)_{\pi\tau}=\textstyle\sum_\sigma[\sigma:\tau]\cF'_{\pi\sigma\restr\pi\tau}\Theta_\sigma x_\sigma=\Theta_\tau(\delta x)_\tau.
\end{equation*}
Taking adjoints, $\Theta^k(\delta^k)^*=(\delta'^k)^*\Theta^{k+1}$, and the Laplacian identity follows. For $D^0$, $\Theta_v^*\cF'^*\cF'\Theta_v=(\cF'\Theta_v)^*(\cF'\Theta_v)=(\Theta_e\cF)^*(\Theta_e\cF)=\cF^*\cF$; then $W^0=D^0-\Delta^0$.
(ii) The same computation with $T$ in place of $\Theta$ gives $T^{k+1}\delta^k=\delta^kT^k$. Taking adjoints and using self-adjointness gives $(\delta^k)^*T^{k+1}=T^k(\delta^k)^*$, so $T^k$ commutes with $\Delta^k$. For $D^0$, $\cF^*\cF T_v=\cF^*T_e\cF=(T_e\cF)^*\cF=(\cF T_v)^*\cF=T_v\cF^*\cF$.
\end{proof}

The identities in Example~\ref{ex:weights} follow from~\eqref{eq:lap0}: with $\cF_{v\restr e}=r_{v,e}I$, $(\Delta^0x)_v=\sum_{e\ni v}r_{v,e}^2x_v-\sum_{e=\{v,w\}}r_{v,e}r_{w,e}x_w$. Taking $r_{v,e}=\sqrt{a_e}$ gives $L\otimes I$, and $r_{v,e}=\sqrt{a_e/d_v}$ gives $L_{\mathrm{sym}}\otimes I$.

\section{Proofs for Section~\ref{sec:scattering}}

We use the following standard facts~\cite{schmudgen2012unbounded}: (F1) $f\mapsto f(S,T)$ is a $*$-homomorphism with $\norm{f(S,T)}\le\sup_{\spec(S,T)}|f|$; (F2) $(h\otimes g)(S,T)=h(S)g(T)$; (F3) if a closed subspace reduces $S$ and $T$, then it reduces $f(S,T)$, and the restriction is $f$ of the restricted pair; (F4) $\Theta f(S,T)\Theta^*=f(\Theta S\Theta^*,\Theta T\Theta^*)$ for unitary $\Theta$.

\begin{theorem}[Frames and non-expansiveness]\label{thm:frames}
(a) If the bank has frame bounds $A,B$ on $\spec(S,T)$, then $A^2\norm{x}^2\le\sum_j\norm{f_j(S,T)x}^2\le B^2\norm{x}^2$.

(b) Let $S',T'$ be bounded self-adjoint operators that need not commute. If $\{h_{j_1}\}$ has frame bounds $(A_1,B_1)$ on $\spec(S')$ and $\{g_{j_2}\}$ has frame bounds $(A_2,B_2)$ on $\spec(T')$, then $\{h_{j_1}(S')g_{j_2}(T')\}_{j_1,j_2}$ has frame bounds $(A_1A_2,B_1B_2)$. If instead $\{h_j\}$ and $\{g_j\}$ share one index and have upper frame bounds $B_1$ on $\spec(S')$ and $B_2$ on $\spec(T')$, then $\{h_j(S')g_j(T')\}_j$ has upper frame bound $B_1B_2$.

(c) Under (N1) and an upper frame bound $B$ on $\spec(S,T)$, for all $x,y$ and every depth $\ell$,
\begin{equation*}
\textstyle\sum_{|p|=\ell}\norm{U[p]x-U[p]y}^2\le B^{2\ell}\norm{x-y}^2,
\end{equation*}
and $\norm{\Phi_L(x)-\Phi_L(y)}\le\norm{R}\big(\sum_{\ell<L}B^{2\ell}\big)^{1/2}\norm{x-y}$.

(d) If the bank is tight on $\spec(S,T)$ and (N2) holds, then $\sum_{|p|=\ell}\norm{U[p]x}^2=\norm{x}^2$ for every $\ell$.
\end{theorem}

\begin{proof}[Proof of Theorem~\ref{thm:frames}]
(a) $\sum_j\norm{f_j(S,T)x}^2=\int\sum_j|f_j|^2\,d\mathsf E_x$, by (F1) and monotone convergence, and $\mathsf E_x$ is supported on $\spec(S,T)$ with total mass $\norm{x}^2$.
(b) Put $y_{j_2}:=g_{j_2}(T')x$. The one-operator case of (a), applied first to $S'$ and then to $T'$, gives
\begin{equation*}
\textstyle A_1^2A_2^2\norm{x}^2\le A_1^2\sum_{j_2}\norm{y_{j_2}}^2\le\sum_{j_1,j_2}\norm{h_{j_1}(S')y_{j_2}}^2,
\end{equation*}
and the same chain with upper bounds gives $B_1^2B_2^2\norm{x}^2$. For a shared index, $\sum_j\norm{h_j(S')g_j(T')x}^2\le\sup_j\norm{h_j(S')}^2\sum_j\norm{g_j(T')x}^2\le B_1^2B_2^2\norm{x}^2$, since $\norm{h_j(S')}\le\sup_{\spec(S')}|h_j|\le B_1$ by (F1).
(c) Induct on $\ell$: by (N1) and (a), $\sum_j\sum_{|p|=\ell}\norm{\varrho(f_jU[p]x)-\varrho(f_jU[p]y)}^2\le B^2\sum_{|p|=\ell}\norm{U[p]x-U[p]y}^2$. Summing $\norm{R}^2$ times these bounds over $\ell<L$ gives the second claim.
(d) By (N2) and tightness, $\sum_j\norm{\varrho(f_j(S,T)z)}^2=\norm{z}^2$; induct.
\end{proof}

\begin{theorem}[Equivariance]\label{thm:equiv}
Let $\Theta:(\sX,\cF)\to(\sX',\cF')$ be an isomorphism, and let $(S,T,\varrho,R)$ and $(S',T',\varrho',R')$ define two transforms with the same bank. If $\Theta^kS\Theta^{k*}=S'$, $\Theta^kT\Theta^{k*}=T'$, and $\varrho'\circ\Theta^k=\Theta^k\circ\varrho$, then $U'[p]\Theta^kx=\Theta^kU[p]x$ for every path. If moreover $R'\Theta^k=R$, then $\Phi'_L(\Theta^kx)=\Phi_L(x)$.
\end{theorem}

\begin{proof}[Proof of Theorem~\ref{thm:equiv}]
By (F4), $f_j(S',T')\Theta^k=\Theta^kf_j(S,T)$. If $U'[p]\Theta^kx=\Theta^kU[p]x$, then $U'[(p,j)]\Theta^kx=\varrho'(\Theta^kf_j(S,T)U[p]x)=\Theta^kU[(p,j)]x$. Apply $R'$ and use $R'\Theta^k=R$.
\end{proof}

\section{Proofs for Section~\ref{sec:discretization}}

\begin{lemma}\label{lem:strong}
(i) $\spec(S_d)\subseteq\conv\spec(S)$ and $\spec(\hat S_d)\subseteq K_S$, and similarly for $T$. (ii) $\hat S_d\to S$ and $\hat T_d\to T$ strongly. (iii) If $\hat S_d$ and $\hat T_d$ commute and $f$ is continuous on $Q$, then $f(\hat S_d,\hat T_d)\to f(S,T)$ strongly; for separable $f=h\otimes g$, $h(\hat S_d)g(\hat T_d)\to h(S)g(T)$ strongly without commutation.
\end{lemma}
\begin{proof}
(i) For unit $y\in H_d$, $\inner{S_dy}{y}=\inner{Sy}{y}$, and $\hat S_d=S_d\oplus0$. (ii) $\norm{(P_dSP_d-S)y}\le\norm{S}\norm{(P_d-I)y}+\norm{(P_d-I)Sy}\to0$. (iii) Products and sums of uniformly bounded, strongly convergent sequences converge strongly, so $p(\hat S_d,\hat T_d)\to p(S,T)$ for every polynomial $p$. Given $\varepsilon>0$, choose $p$ with $\sup_Q|f-p|<\varepsilon$ (Stone--Weierstrass). Since all joint spectra lie in $Q$, (F1) bounds both $\norm{f(\hat S_d,\hat T_d)-p(\hat S_d,\hat T_d)}$ and $\norm{f(S,T)-p(S,T)}$ by $\varepsilon$. The separable case uses the one-variable version for each factor.
\end{proof}

\begin{lemma}\label{lem:commpres}
If $P_d$ commutes with $S$, then $\hat S_d=SP_d$, and $\hat S_d$ commutes with $\hat T_d$; the same holds with the roles of $S$ and $T$ exchanged. In general, $[\hat S_d,\hat T_d]=P_d\big(T(I-P_d)S-S(I-P_d)T\big)P_d$.
\end{lemma}
\begin{proof}
If $P_dS=SP_d$, then $\hat S_d\hat T_d=SP_dTP_d=P_dSTP_d=P_dTSP_d=P_dTP_dS=\hat T_d\hat S_d$. The general identity follows by expanding $P_dSP_dTP_d$ with $P_d=I-(I-P_d)$ in the middle, and similarly for $P_dTP_dSP_d$.
\end{proof}

\begin{lemma}[Error recursion]\label{lem:master}
Assume (M), and let $F^d_j:=f_j(\hat S_d,\hat T_d)$, or $h_j(\hat S_d)g_j(\hat T_d)$ for separable banks. Then $F^d_j$ leaves $H_d$ invariant and agrees there with $f_j(S_d,T_d)$, $U_d[p]P_dx\in H_d$, $e_\emptyset(x)=\norm{(I-P_d)x}$, and
\begin{equation*}
e_{(p,j)}(x)\le\norm{F^d_j}\,e_p(x)+\norm{(F^d_j-f_j(S,T))U[p]x},
\end{equation*}
with $\norm{F^d_j}\le\sup_Q|f_j|$, or $\le\sup_{K_S}|h_j|\sup_{K_T}|g_j|$ in the separable case.
\end{lemma}
\begin{proof}
$H_d$ reduces $\hat S_d$ and $\hat T_d$, which vanish on $H_d^\perp$. By (F3), $F^d_j=f_j(S_d,T_d)\oplus f_j(0,0)I$. Induction with (M) gives $U_d[p]P_dx\in H_d$. Then
\begin{multline*}
e_{(p,j)}=\norm{\varrho(F^d_jU_d[p]P_dx)-\varrho(f_j(S,T)U[p]x)}\\
\le\norm{F^d_j(U_d[p]P_dx-U[p]x)}+\norm{(F^d_j-f_j(S,T))U[p]x}.
\end{multline*}
The norm bounds follow from Lemma~\ref{lem:strong}(i) and (F1).
\end{proof}

\begin{proof}[Proof of Proposition~\ref{prop:subsheaf}]
If $v\restr\sigma\restr\tau$, then $\cF_{\sigma\restr\tau}\cF_{v\restr\sigma}(V_v)=\cF_{v\restr\tau}(V_v)\subseteq\cF_d(\tau)$, so the restriction maps of $\cF$ map $\cF_d(\sigma)$ into $\cF_d(\tau)$, and functoriality is inherited. Since only $v$ itself is a vertex face of $v$, $\cF_d(v)=V_v$. The dimension bound is immediate. The coboundary of $\cF_d$ is $\delta^0|_{H_d}$, which takes values in $C^1(\cF_d)\subseteq C^1(\cF)$. For $x\in H_d$ and $y\in C^1(\cF_d)$, $\inner{\delta^0x}{y}=\inner{x}{P_d(\delta^0)^*y}$, so the adjoint of $\delta^0|_{H_d}$ is $P_d(\delta^0)^*|_{C^1(\cF_d)}$, and $\Delta^0_{\cF_d}=P_d(\delta^0)^*\delta^0P_d|_{H_d}$. The same computation applied to the blocks $\cF_{v\restr e}^*\cF_{v\restr e}$ gives $D^0_{\cF_d}=P_dD^0P_d|_{H_d}$, and $W^0_{\cF_d}=D^0_{\cF_d}-\Delta^0_{\cF_d}$.

For the last claim, (M) makes $\varrho|_{H_d}$ a stalkwise modulus on $\cF_d$, $S_d$ is the same combination of $\Delta^0_{\cF_d}$, $D^0_{\cF_d}$, $W^0_{\cF_d}$, and $I$, and the bank is defined on $K_{S_d}\times K_{T_d}\subseteq Q$ by Lemma~\ref{lem:strong}(i). It remains to show that $T_d$ is induced by a self-adjoint endomorphism of $\cF_d$ and commutes with $S_d$. If $P_d$ commutes with $T$, then $T_\sigma\cF_{v\restr\sigma}(V_v)=\cF_{v\restr\sigma}T_v(V_v)\subseteq\cF_{v\restr\sigma}(V_v)$, so $\cF_d(\sigma)$ reduces $T_\sigma$; the restrictions $T_\sigma|_{\cF_d(\sigma)}$ form a self-adjoint endomorphism of $\cF_d$ that induces $T_d$, and $S_d$ commutes with $T_d$ by Lemma~\ref{lem:commpres}. Under the second condition, let $P_{\cF_d(\sigma)}$ be the orthogonal projection onto $\cF_d(\sigma)$; the condition says $\cF_{v\restr\sigma}P_{v,d}=P_{\cF_d(\sigma)}\cF_{v\restr\sigma}$. For $x\in V_v$ this gives $\cF_{v\restr\sigma}P_{v,d}T_vx=P_{\cF_d(\sigma)} T_\sigma\cF_{v\restr\sigma}x$, so the self-adjoint compressions $P_{\cF_d(\sigma)} T_\sigma|_{\cF_d(\sigma)}$ satisfy the vertex relations, functoriality carries these to every face relation, and they induce $T_d$. The condition also gives $\delta^0P_d=(\bigoplus_eP_{\cF_d(e)})\delta^0$, so $P_d$ commutes with $\Delta^0$ and, blockwise, with $D^0$ and $W^0$, and Lemma~\ref{lem:commpres} again shows that $S_d$ and $T_d$ commute. Some condition is needed: in the sheaf of the proof of Proposition~\ref{prop:counter}, with the self-adjoint endomorphism $T_\sigma:=U+U^*$ and $d=2$, the vector $e_1=\cF_{v\restr e}e_1=\cF_{w\restr e}e_0$ would have to be sent both to $\cF_{v\restr e}P_{v,d}Te_1=e_0$ and to $\cF_{w\restr e}P_{w,d}Te_0=e_2$.
\end{proof}

\begin{proof}[Proof of Theorem~\ref{thm:pointwise}]
(a) By induction with Lemma~\ref{lem:master}: $e_\emptyset\to0$ because $P_d\to I$ strongly, and the second term in the recursion tends to $0$ by Lemma~\ref{lem:strong}(iii) applied to the fixed vector $U[p]x$. When $\hat S_d,\hat T_d$ commute, the joint form applies; otherwise the bank is separable.
(b) There are finitely many paths with $|p|<L$, and $\norm{\phi_d[p]-\phi[p]}\le\norm{R}e_p$. By Theorem~\ref{thm:frames}(b),(c), applied to the truncated pair, the maps $x\mapsto\Phi_{L,d}(P_dx)$ and $\Phi_L$ are Lipschitz with the common constant $\mathrm{Lip}:=\norm{R}(\sum_{\ell<L}B^{2\ell})^{1/2}$. Given a compact set and $\varepsilon>0$, choose a finite $\varepsilon$-net $\{x_i\}$. For $\norm{x-x_i}\le\varepsilon$, the error at $x$ is at most $2\,\mathrm{Lip}\,\varepsilon$ plus the error at $x_i$.
(c) Fix $\ell$, $x$, and $\varepsilon>0$. By Theorem~\ref{thm:frames}(d), $\sum_{|p|=\ell}\norm{U[p]x}^2=\norm{x}^2$, so there is a finite set $\Pi$ of paths with $\sum_{p\notin\Pi}\norm{U[p]x}^2<\varepsilon$. On the truncated side the filters have upper frame bound $1$: if $S_d$ and $T_d$ commute, because $\spec(S_d,T_d)\subseteq Q$; otherwise because $\sum_{j_1}|h_{j_1}(\lambda)|^2\sum_{j_2}|g_{j_2}(\mu)|^2=1$ on $Q$ forces both sums to be constant, with product $1$, and Theorem~\ref{thm:frames}(b) applies. Tightness on $Q$ alone would not suffice for non-commuting truncations: the shared-index bank $(\sqrt{\lambda\mu},\sqrt{1-\lambda}\,\mu,\sqrt{(1-\lambda)(\mu-\mu^2)},\sqrt{1-\mu})$ is tight on $[0,1]^2$, yet $\sum_j\norm{h_j(S')g_j(T')y}^2>\norm{y}^2$ for $S'=I-rr^\top$ with $r=(1,1)/\sqrt2$, $T'=\mathrm{diag}(1,\tfrac12)$, and some $y$. With (N1), $\sum_{|p|=\ell}\norm{U_d[p]P_dx}^2\le\norm{x}^2$. By (a), $\sum_{p\in\Pi}\norm{U_d[p]P_dx}^2\to\sum_{p\in\Pi}\norm{U[p]x}^2>\norm{x}^2-\varepsilon$, so $\limsup_d\sum_{p\notin\Pi}\norm{U_d[p]P_dx}^2\le\varepsilon$. Hence
\begin{equation*}
\textstyle\sum_{|p|=\ell}e_p^2\le\sum_{p\in\Pi}e_p^2+2\sum_{p\notin\Pi}\big(\norm{U_d[p]P_dx}^2+\norm{U[p]x}^2\big),
\end{equation*}
whose $\limsup$ is at most $4\varepsilon$. Sum over $\ell<L$ and multiply by $\norm{R}^2$.
\end{proof}

\begin{proof}[Proof of Theorem~\ref{thm:adapted}]
Since $P_d$ commutes with $S$ and $T$, both $H_d$ and $H_d^\perp$ reduce every $f_j(S,T)$, and by (F3) $f_j(S,T)|_{H_d}=f_j(S_d,T_d)$. Induction with the splitting property gives $U[p](a+b)=U[p]a+U[p]b$ for $a\in H_d$ and $b\in H_d^\perp$, with $U[p]a\in H_d$ equal to the truncated propagator $U_d[p]a$, and $U[p]b\in H_d^\perp$. With $a=P_dx$ and $b=(I-P_d)x$, $e_p(x)=\norm{U[p](I-P_d)x}$. Theorem~\ref{thm:frames}(c) with $y=0$, using $U[p]0=0$, gives the bound.
\end{proof}

\begin{lemma}[Hilbert--Schmidt Lipschitz estimate~\cite{kittaneh1985lipschitz}]\label{lem:hs}
Let $A,B$ be compact self-adjoint operators with $A-B$ Hilbert--Schmidt, and let $f$ be real and $L$-Lipschitz on $\conv(\spec A\cup\spec B)$. Then $\norm{f(A)-f(B)}_\HS\le L\norm{A-B}_\HS$.
\end{lemma}
\begin{proof}
Choose orthonormal eigenbases $\{u_i\}$ of $A$ and $\{v_k\}$ of $B$, with eigenvalues $\alpha_i$ and $\beta_k$. Then $\inner{u_i}{(f(A)-f(B))v_k}=(f(\alpha_i)-f(\beta_k))\inner{u_i}{v_k}$ and $\inner{u_i}{(A-B)v_k}=(\alpha_i-\beta_k)\inner{u_i}{v_k}$. Hence each matrix entry of $f(A)-f(B)$ is bounded in absolute value by $L$ times the corresponding entry of $A-B$. Sum the squares.
\end{proof}

\begin{proof}[Proof of Theorem~\ref{thm:compact}]
\emph{Step 1.} $S$ commutes with $P_d$ and $T$, hence with $\hat T_d$. Write $S=\sum_i\lambda_iE_i$ with spectral projections $E_i$, which commute with $P_d$, $T$, and $\hat T_d$.

\emph{Step 2.} For $f$ with $f(\lambda,0)=0$ on $K_S$, $f(\hat S_d,\hat T_d)=f(S,\hat T_d)$. Indeed, $H_d$ and $H_d^\perp$ reduce both pairs. On $H_d$, $\hat S_d=S$. On $H_d^\perp$, the first pair is $(0,0)$, giving $f(0,0)=0$, and the second is $(S,0)$, giving $\sum_if(\lambda_i,0)E_i=0$.

\emph{Step 3.} By Step 1, $f(S,T)=\sum_iE_if(\lambda_i,T)E_i$, and likewise for $\hat T_d$. The summands act on orthogonal subspaces, and Lemma~\ref{lem:hs} applies to the compact restrictions of $T$ and $\hat T_d$ to $\ran E_i$. Hence $\norm{(f(S,\hat T_d)-f(S,T))z}\le L_f\norm{\hat T_d-T}_\HS\norm{z}$.

\emph{Step 4.} The blocks $(I-P_d)TP_d$, $(I-P_d)T(I-P_d)$, and $P_dT(I-P_d)$ of $T-\hat T_d$ are mutually orthogonal in the Hilbert--Schmidt inner product, so $\norm{T-\hat T_d}_\HS^2=\norm{(I-P_d)T}_\HS^2+\norm{P_dT(I-P_d)}_\HS^2\le2\tau_d^2$. Also $\tau_d\to0$: $\norm{(I-P_d)T}_\HS^2=\sum_i\norm{(I-P_d)Tb_i}^2$ for an orthonormal basis $\{b_i\}$, each term tends to $0$, and the sum is dominated by $\norm{T}_\HS^2$.

\emph{Step 5.} Let $E_\ell:=(\sum_{|p|=\ell}e_p^2)^{1/2}$. Since $f_j(S,\hat T_d)$ vanishes on $H_d^\perp$ (Step 2), $f_j(\hat S_d,\hat T_d)P_dx=f_j(S,\hat T_d)x$. Steps 2--4 then give $E_1\le\sqrt2\Lambda\tau_d\norm{x}$. For $\ell\ge1$, Minkowski's inequality and (N1) give
\begin{align*}
E_{\ell+1}&\le\Big(\textstyle\sum_{p,j}\norm{f_j(S,\hat T_d)(U_d[p]P_dx-U[p]x)}^2\Big)^{1/2}\\
&\quad+\Big(\textstyle\sum_{p,j}\norm{(f_j(S,\hat T_d)-f_j(S,T))U[p]x}^2\Big)^{1/2}\\
&\le B\,E_\ell+\sqrt2\Lambda\tau_d\Big(\textstyle\sum_{|p|=\ell}\norm{U[p]x}^2\Big)^{1/2}\\
&\le B\,E_\ell+\sqrt2\Lambda\tau_dB^\ell\norm{x}.
\end{align*}
Here we used the frame bound on $\spec(S,\hat T_d)\subseteq\spec(S)\times K_T$ and Theorem~\ref{thm:frames}(c). Solving the recursion gives $E_\ell\le\sqrt2\,\ell B^{\ell-1}\Lambda\tau_d\norm{x}$.
\end{proof}

\begin{proof}[Proof of Theorem~\ref{thm:smooth}]
For a polynomial $q$ in $T$ and $y\in\mathcal X$, write $T^k-\hat T_d^k=\sum_{i=0}^{k-1}\hat T_d^{\,i}(T-\hat T_d)T^{k-1-i}$. For $z\in\mathcal X$,
\begin{align*}
\norm{(T-\hat T_d)z}&\le\norm{(I-P_d)Tz}+\norm{T}\norm{(I-P_d)z}\\
&\le\varepsilon_d(M_{\mathcal X}+M_0)\norm{z}_{\mathcal X}.
\end{align*}
With $\norm{\hat T_d^{\,i}}\le M_0^i$ and $\norm{T^{k-1-i}y}_{\mathcal X}\le M_{\mathcal X}^{k-1-i}\norm{y}_{\mathcal X}$, this gives $\norm{(q(T)-q(\hat T_d))y}\le\varepsilon_d\,a(q)\norm{y}_{\mathcal X}$; the same holds for $S$. This argument never applies $P_d$ to elements of $\mathcal X$ inside the $\mathcal X$-norm, so $P_d$ need not be bounded on $\mathcal X$. For a separable filter,
\begin{multline*}
h(S)g(T)-h(\hat S_d)g(\hat T_d)\\
=h(\hat S_d)(g(T)-g(\hat T_d))+(h(S)-h(\hat S_d))g(T),
\end{multline*}
so the second term of Lemma~\ref{lem:master} is at most $\varepsilon_da_j\norm{U[p]x}_{\mathcal X}$. By (b) and (c), $\norm{U[p]x}_{\mathcal X}\le\prod_{i}m_{j_i}\norm{x}_{\mathcal X}$, and $e_\emptyset\le\varepsilon_d\norm{x}_{\mathcal X}$ by (a). Unrolling $e_{(p,j)}\le\beta_je_p+\varepsilon_da_j\prod_{i}m_{j_i}\norm{x}_{\mathcal X}$ gives $\kappa_p$.
\end{proof}

\begin{remark}[Smoothness scales]\label{rem:scales}
(i) Given orthonormal bases $\sB_\sigma=\{b_{\sigma,i}\}$, nondecreasing weights $w_i\ge1$, and $s>0$, let $\norm{y}_{\mathcal X}^2:=\sum_\sigma\sum_iw_i^{2s}|\inner{y_\sigma}{b_{\sigma,i}}|^2$ and let $P_{\sigma,d}$ project onto the first $d$ basis vectors. Then (a) holds with $\varepsilon_d=w_{d+1}^{-s}$, and the frame modulus preserves $\norm{\cdot}_{\mathcal X}$ exactly, so (c) holds. Condition (b) is a decay condition on the matrix entries of $S$ and $T$.
(ii) For stalks $L^2(\T)$, $\norm{y}_{\mathcal X}^2:=\sum_\sigma(\norm{y_\sigma}^2+\norm{y_\sigma'}^2)$, and averaging over $d$ equal arcs, Wirtinger's inequality on each arc gives (a) with $\varepsilon_d=1/(\pi d)$. The pointwise modulus satisfies (c) because $|y|'=\mathrm{sgn}(y)\,y'$ almost everywhere. Condition (b) holds, for example, for $S=S_0\otimes I$ and convolution operators $T$.
\end{remark}

\begin{proposition}[No uniform convergence in general]\label{prop:counter}
There are a Hilbert sheaf on a graph with one edge, truncations satisfying (M) for the frame modulus, and a two-element polynomial filter bank, tight on $\spec(\Delta^0)$, such that, with $S=\Delta^0$ and $T=0$, $\sup_{\norm{x}\le1}e_{(1)}(x)\ge\tfrac12$ for every $d$.
\end{proposition}


\begin{proof}[Proof of Proposition~\ref{prop:counter}]
Take vertices $v,w$ and an edge $e$, all stalks $\ell^2(\mathbb Z)$, $\cF_{v\restr e}=I$, and $\cF_{w\restr e}=U$, the bilateral shift $Ue_n=e_{n+1}$. By~\eqref{eq:lap0}, $\Delta^0=I-W$ with $W=\begin{pmatrix}0&U\\U^*&0\end{pmatrix}$, and $W^2=I$, so $\spec(\Delta^0)=\{0,2\}$. The bank $f_1(\lambda)=1-\lambda/2$, $f_2(\lambda)=\lambda/2$ is tight on $\{0,2\}$ and has upper bound $1$ on $[0,2]$. Order both bases as $e_0,e_1,e_{-1},e_2,e_{-2},\dots$, let $P_d$ project onto the first $d$ elements, and use the frame modulus in this basis, so (M) holds. Let $n$ be the largest index with $e_n\in\ran P_d$ and $x:=(0,e_n)$, a unit vector in $H_d$. Then $Wx=(e_{n+1},0)\perp H_d$, so $\hat W_dx=0$. Hence $f_1(\Delta^0_d)x=\tfrac12x$, while $f_1(\Delta^0)x=\tfrac12(x+Wx)=\tfrac12(e_{n+1},e_n)$. Both have nonnegative coordinates and are unchanged by the modulus, so $e_{(1)}(x)=\tfrac12\norm{(e_{n+1},0)}=\tfrac12$.
\end{proof}

\begin{remark}[Basis alignment]\label{rem:alignment}
The sheaf in Proposition~\ref{prop:counter} is gauge-equivalent to the constant sheaf. If the basis at $w$ is replaced by the transported basis $\{U^*e_i\}$, then $U$ maps $\ran P_{w,d}$ onto $\ran P_{v,d}$. Hence $P_d$ commutes with $W$ and $\Delta^0$, and Theorem~\ref{thm:adapted} gives exactness. Convergence therefore depends on how the truncation bases align with the restriction maps, not only on the isomorphism class of the sheaf.
\end{remark}

\begin{remark}[H\"older wavelets]
Wavelets of the form $\psi_j(\lambda)=(G(2^{j-1}\lambda)^2-G(2^j\lambda)^2)^{1/2}$ with $G(\lambda)=e^{-\lambda}$ behave like $\sqrt\lambda$ near $0$ and are not Lipschitz. For finite banks, operator H\"older estimates~\cite{aleksandrov2010operator}, combined with $\norm{\cdot}\le\norm{\cdot}_\HS$, suggest an analog of Theorem~\ref{thm:compact} with $\tau_d$ replaced by a constant multiple of $\tau_d^{1/2}$.
\end{remark}

\begin{remark}[The truncation basis selects the nonlinearity]
On $L^2(\T)$ with the real trigonometric basis, the frame modulus leaves $\cos2\pi\theta$ unchanged, since its only coefficient is positive, whereas the pointwise modulus returns $|\cos2\pi\theta|$. Frequency truncations satisfy (M) for the frame modulus but not for the pointwise modulus. A truncated transform that applies the entrywise modulus to Fourier coordinates therefore converges, by Theorem~\ref{thm:pointwise}, to the frame-modulus transform and not to the pointwise one.
\end{remark}

\section{Statements and proofs for Section~\ref{sec:stgst}}

\subsection{ST-GST}

We recall~\cite{pan2021spatio}. A signal is $X\in\R^{N\times m}$, with symmetric spatial and temporal shift operators $S_s\in\R^{N\times N}$ and $S_t\in\R^{m\times m}$. Separable filtering is
\begin{equation}\label{eq:sep}
X\mapsto H(S_s)\,X\,G(S_t)^\top,
\end{equation}
and given spatial wavelets $\{H_{j_1}\}$ and temporal wavelets $\{G_{j_2}\}$, a scattering layer maps a tree node $Z$ to
\begin{equation}\label{eq:layer}
Z^{(j_1,j_2)}=\big|H_{j_1}(S_s)\,Z\,G_{j_2}(S_t)^\top\big|\quad\text{(entrywise)}.
\end{equation}
Starting from $Z(\emptyset)=X$, each tree node $Z(p)$ is pooled by $\cU\in\{\cU_s,\cU_t,\cU_{st}\}$, the averages over space, time, or both, and $\Phi^{\mathrm{ST}}_L(X):=(\cU(Z(p)))_{|p|<L}$. Joint ST-GST applies graph scattering with a product-graph shift~\cite{sandryhaila2014big}: $S_\otimes=S_s\otimes S_t$ (Kronecker), $S_\square=S_s\otimes I+I\otimes S_t$ (Cartesian), or $S_\boxtimes=S_\otimes+S_\square$ (strong), with wavelets $\{\chi_j(S_\star)\}$.

\begin{construction}[Spatio-temporal sheaf]\label{con:st}
Let the spatial graph $G_s$ have $N$ vertices and weights $a_e\ge0$. Let $\cF$ have all stalks $\R^m$ and $\cF_{v\restr e}=\sqrt{a_e}\,I_m$, and use the frame modulus in the standard basis, which is the entrywise absolute value. Identify $C^0\cong\R^{N\times m}$ by row-major vectorization, so that $(M_1\otimes M_2)\vecr(Z)=\vecr(M_1ZM_2^\top)$. Set $S:=S_s\otimes I_m$ and $T:=I_N\otimes S_t$, the latter induced by the endomorphism $T_\sigma=S_t$. If $S_s=A_s$ or $S_s=L_s$, then $S=W^0$ or $S=\Delta^0$ by Example~\ref{ex:weights}.
\end{construction}

\begin{theorem}[ST-GST]\label{thm:stgst}
In Construction~\ref{con:st}, with readout $R=\cU$:
\begin{enumerate}[\setlength{\IEEElabelindent}{0pt}]
\item[(a)] For the separable bank $f_{(j_1,j_2)}=h_{j_1}\otimes g_{j_2}$ with $H_{j_1}=h_{j_1}(S_s)$ and $G_{j_2}=g_{j_2}(S_t)$, $\Phi_L(X)=\Phi^{\mathrm{ST}}_L(X)$ for every $X$ and $L$. The frame bounds of the separable bank are the products of the spatial and temporal frame bounds.
\item[(b)] For the joint bank $f_j=\chi_j\circ\varphi_\star$ with $\varphi_\otimes(\lambda,\mu)=\lambda\mu$, $\varphi_\square(\lambda,\mu)=\lambda+\mu$, or $\varphi_\boxtimes(\lambda,\mu)=\lambda\mu+\lambda+\mu$, $\Phi_L$ is the joint ST-GST on the corresponding product graph.
\end{enumerate}
\end{theorem}

\begin{proof}[Proof of Theorem~\ref{thm:stgst}]
(a) By the Kronecker identity, $S$ acts as $Z\mapsto S_sZ$ and $T$ as $Z\mapsto ZS_t$; they commute. With $S_s=\sum_i\lambda_iv_iv_i^\top$ and $S_t=\sum_k\mu_ku_ku_k^\top$, the joint spectral measure assigns $(v_iv_i^\top)\otimes(u_ku_k^\top)$ to $(\lambda_i,\mu_k)$. Hence $f_{(j_1,j_2)}(S,T)=h_{j_1}(S_s)\otimes g_{j_2}(S_t)$, which acts as $Z\mapsto H_{j_1}ZG_{j_2}^\top$, i.e.,~\eqref{eq:sep}. The frame modulus in the standard basis of each stalk is the entrywise absolute value of the matrix. Thus $U[(p,(j_1,j_2))]X=|H_{j_1}U[p]X\,G_{j_2}^\top|$, which is~\eqref{eq:layer}. Since $U[\emptyset]X=X=Z(\emptyset)$, induction gives $U[p]X=Z(p)$, and applying $\cU$ gives the claim. The frame statement is Theorem~\ref{thm:frames}(b).
(b) Here $ST=S_\otimes$, $S+T=S_\square$, and $ST+S+T=S_\boxtimes$. Since $\varphi_\star(S,T)$ is the corresponding product-graph shift, $f_j(S,T)=\chi_j(\varphi_\star(S,T))=\chi_j(S_\star)$. The cascade and pooling coincide as in (a).
\end{proof}

The best-performing configuration in~\cite{pan2021spatio} uses geometric wavelets $q_j(P)=P^{2^{j-1}}-P^{2^j}$~\cite{gao2019geometric} of lazy random walks $P=\tfrac12(I+AD^{-1})$, which are not symmetric.

\begin{theorem}[Lazy-random-walk ST-GST]\label{thm:lazy}
Let $P_s,P_t$ be the spatial and temporal lazy random walks, with degree matrices $D_s,D_t$, and let $\tilde P_\star:=\tfrac12(I+D_\star^{-1/2}A_\star D_\star^{-1/2})$. Let $Z(p)$ be the tree~\eqref{eq:layer} with $H_{j_1}=q_{j_1}(P_s)$ and $G_{j_2}=q_{j_2}(P_t)$ from input $X$, and $\tilde Z(p)$ the tree with $q_{j_1}(\tilde P_s)$ and $q_{j_2}(\tilde P_t)$ from $\tilde X:=D_s^{-1/2}XD_t^{-1/2}$. Then $Z(p)=D_s^{1/2}\tilde Z(p)D_t^{1/2}$ for every path. Consequently $\Phi^{\mathrm{ST}}_L(X)$ is the transform of Theorem~\ref{thm:stgst}(a) evaluated at $\tilde X$, with $S=\tilde P_s\otimes I$ and $T=I\otimes\tilde P_t$, and readout $Y\mapsto\cU(D_s^{1/2}YD_t^{1/2})$. Here $\tilde P_s\otimes I=I-\tfrac12\Delta^0$ for the sheaf with $\cF_{v\restr e}=\sqrt{a_e/d_v}\,I$.
\end{theorem}

\begin{proof}[Proof of Theorem~\ref{thm:lazy}]
Since $D^{-1/2}PD^{1/2}=\tilde P$, we have $q_j(P)=D^{1/2}q_j(\tilde P)D^{-1/2}$, and $q_j(P)^\top=D^{-1/2}q_j(\tilde P)D^{1/2}$ because $\tilde P$ is symmetric. If $Z=D_s^{1/2}\tilde ZD_t^{1/2}$, then
\begin{equation*}
H_{j_1}ZG_{j_2}^\top=D_s^{1/2}\big(q_{j_1}(\tilde P_s)\,\tilde Z\,q_{j_2}(\tilde P_t)\big)D_t^{1/2}.
\end{equation*}
Multiplication by positive diagonal matrices commutes with the entrywise absolute value, and $Z(\emptyset)=X=D_s^{1/2}\tilde XD_t^{1/2}$, so induction gives the identity. Pooling gives the consequence, and Theorem~\ref{thm:stgst}(a) applies to the symmetric shifts. By Example~\ref{ex:weights}, $\Delta^0=L_{\mathrm{sym}}\otimes I$ for the degree-normalized sheaf, and $\tilde P_s=I-\tfrac12L_{\mathrm{sym}}$.
\end{proof}

\subsection{Continuous time}

In continuous time, take the same construction with stalks $L^2(\T)$, $T=I\otimes C$ for the convolution $Cy=\omega*y$ with an even $\omega\in H^1(\T)$ with Fourier coefficients in $[0,1]$, the pointwise modulus, the space-time average as readout, and averaging over $d$ equal arcs as truncation. For finite separable banks whose temporal filters vanish at $0$ and are Lipschitz on $[0,1]$, the truncated transform is exactly ST-GST on the bin averages, with the temporal shift $S_t^{(d)}$ induced by $C$, and its coefficients of order $\ell\ge1$ are within $\sqrt2\,\ell B^{\ell-1}\Lambda\norm{\omega'}_{L^2}\norm{x}/(\pi d)$ of the continuous-time ones, with $B$ and $\Lambda$ from Corollary~\ref{cor:ct}. So $S_t^{(d)}$ diffuses over a fixed physical time, a fixed lazy walk on $d$ samples over a vanishing one, and consistency across sampling rates requires the former.

Let $\T=\R/\mathbb Z$ and let $\omega\in H^1(\T)$ be even with Fourier coefficients in $[0,1]$; for instance, a periodized heat kernel. Convolution $Cy:=\omega*y$ is then Hilbert--Schmidt with $0\le C\le I$. Take the sheaf of Construction~\ref{con:st} with stalks $L^2(\T)$ instead of $\R^m$, set $S:=S_s\otimes I$ and $T:=I_N\otimes C$, and use the pointwise modulus and the readout $R(y):=N^{-1}\sum_v\int_\T y_v$. Truncate by $P_d:=I_N\otimes E_d$, where $E_d$ averages over the arcs $I_i=[\tfrac{i-1}d,\tfrac id)$. For an input $x$, let $\bar X^{(d)}_{v,i}:=d\int_{I_i}x_v$ be its bin averages, and define the temporal shift
\begin{equation*}
S_t^{(d)}:=\Big(d\textstyle\int_{I_i}\int_{I_k}\omega(\theta-\theta')\,d\theta'\,d\theta\Big)_{i,k=1}^d,
\end{equation*}
a symmetric circulant matrix with spectrum in $[0,1]$.

\begin{corollary}[Consistency of ST-GST in continuous time]\label{cor:ct}
Take a finite separable bank $h_{j_1}\otimes g_{j_2}$ with $g_{j_2}(0)=0$ and $g_{j_2}$ Lipschitz on $[0,1]$ with constant $L_{j_2}$, for example $g_j(\mu)=\mu^{2^{j-1}}-\mu^{2^j}$. Let $B$ be an upper frame bound on $\spec(S_s)\times[0,1]$, and $\Lambda^2:=\sum_{j_1,j_2}(\sup_{\spec(S_s)}|h_{j_1}|)^2L_{j_2}^2$. Then:
\begin{enumerate}[\setlength{\IEEElabelindent}{0pt}]
\item[(a)] $\Phi_{L,d}(P_dx)=\Phi^{\mathrm{ST}}_L(\bar X^{(d)})$, the separable ST-GST with shifts $S_s$ and $S_t^{(d)}$ and pooling $\cU_{st}$.
\item[(b)] The order-zero coefficient is exact, and for $\ell\ge1$ and all $x$,
\begin{multline*}
\Big(\textstyle\sum_{|p|=\ell}\big|\Phi^{\mathrm{ST}}_p(\bar X^{(d)})-\phi[p](x)\big|^2\Big)^{1/2}\\
\le\frac{\sqrt2\,\ell B^{\ell-1}\Lambda\,\norm{\omega'}_{L^2}}{\pi d}\,\norm{x}.
\end{multline*}
\item[(c)] For two sampling rates $d,d'$, the corresponding ST-GST features differ by at most the sum of the two bounds in (b).
\end{enumerate}
\end{corollary}

\begin{remark}
Corollary~\ref{cor:ct} specifies temporal diffusion in physical time, through $S_t^{(d)}$. A fixed lazy walk on $d$ samples instead diffuses over a fixed number of samples, which corresponds to a vanishing physical time as $d$ grows; frame-rate consistency requires the former. If instead the transports are integer time lags, the truncation is to Fourier bands, and the modulus acts on each frequency band, then Theorem~\ref{thm:adapted} applies and truncation is exact up to the input tail.
\end{remark}

\begin{lemma}\label{lem:bins}
Let $b_i:=\sqrt d\,\one_{I_i}$. (i) The matrix of $E_dCE_d$ in the basis $\{b_i\}$ is $S_t^{(d)}$, which is symmetric and circulant with spectrum in $[0,1]$. (ii) $\norm{(I-E_d)C}_\HS\le\norm{\omega'}_{L^2}/(\pi d)$. (iii) $|\sum_iY_ib_i|=\sum_i|Y_i|b_i$, and $\int_\T E_dy=\int_\T y$.
\end{lemma}
\begin{proof}
(i) The entries are $\inner{b_i}{Cb_k}=d\int_{I_i}\int_{I_k}\omega(\theta-\theta')\,d\theta'\,d\theta$. They are symmetric because $\omega$ is even, and invariant under $(i,k)\mapsto(i+1,k+1)$ by translation invariance on $\T$. The spectrum lies in $[0,1]$ because $0\le C\le I$ and compressions preserve this. (ii) $(I-E_d)C$ has kernel $(I-E_d)$ applied in $\theta$ to $\omega(\theta-\theta')$. By Wirtinger's inequality on arcs of length $1/d$, $\norm{(I-E_d)f}\le(\pi d)^{-1}\norm{f'}$ for $f\in H^1(\T)$, and $\norm{\partial_\theta\omega(\cdot-\theta')}=\norm{\omega'}$ for every $\theta'$. Integrating over $\theta'$ gives the bound. (iii) The $b_i$ are nonnegative with disjoint supports, and $E_d$ preserves integrals over each arc.
\end{proof}

\begin{proof}[Proof of Corollary~\ref{cor:ct}]
(a) Use the coordinates $Y_{v,i}=\inner{y_v}{b_i}$ on $H_d\cong\R^{N\times d}$. Then $P_dx$ has coordinates $X=d^{-1/2}\bar X^{(d)}$. Since $S$ commutes with $P_d$, $S_d=S_s\otimes I_d$, and $T_d=I_N\otimes S_t^{(d)}$ by Lemma~\ref{lem:bins}(i); the two commute. By Lemma~\ref{lem:bins}(iii), (M) holds and $\varrho|_{H_d}$ is the entrywise absolute value, while $R(y)=N^{-1}d^{-1/2}\sum_{v,i}Y_{v,i}=\sqrt d\,\cU_{st}(Y)$. By Theorem~\ref{thm:stgst}(a), the truncated propagators are the ST-GST tree $Z(p)$ with shifts $S_s,S_t^{(d)}$ from input $X$. Propagators are positively homogeneous of degree one, so $\phi_d[p]=\sqrt d\,\cU_{st}(Z(p)[d^{-1/2}\bar X^{(d)}])=\Phi^{\mathrm{ST}}_p(\bar X^{(d)})$.
(b) The hypotheses of Theorem~\ref{thm:compact} hold: $T=I_N\otimes C$ is Hilbert--Schmidt; $S=S_s\otimes I$ has finite spectrum and commutes with $P_d$ and $T$; $f_j(\lambda,0)=h_{j_1}(\lambda)g_{j_2}(0)=0$; and $\mu\mapsto f_j(\lambda,\mu)$ is Lipschitz with constant $\sup_{\spec(S_s)}|h_{j_1}|\,L_{j_2}$ for $\lambda\in\spec(S_s)$, with $K_T=[0,1]$. Moreover $\tau_d=\sqrt N\norm{(I-E_d)C}_\HS\le\sqrt N\norm{\omega'}_{L^2}/(\pi d)$ by Lemma~\ref{lem:bins}(ii), and $\norm{R}=N^{-1/2}$. Hence the $\ell$-th block of coefficient errors is at most $\norm{R}E_\ell\le\sqrt2\,\ell B^{\ell-1}\Lambda\norm{\omega'}_{L^2}\norm{x}/(\pi d)$. The order-zero coefficient is $R(P_dx)=R(x)$ by Lemma~\ref{lem:bins}(iii).
(c) Apply the triangle inequality through $\Phi_L(x)$.
\end{proof}

\section{ST-GST across sampling rates}\label{app:sampling}

\begin{figure}[t]\centering
\includegraphics[width=\columnwidth]{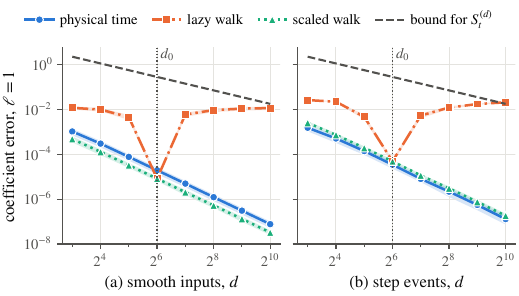}
\caption{Coefficient error of ST-GST on bin averages (mean $\pm$ sd).}\label{fig:sampling}
\end{figure}

ST-GST is defined at one sampling rate, on a graph over the $m$ samples of each recording; as truncations of one sheaf transform, its versions at different rates become comparable. A recording stored by its averages over $m$ bins is the truncation of Example~\ref{ex:sensors} with $d=m$. ST-GST with space-time pooling and the shift $S_t^{(m)}$ that a fixed convolution induces on the bins is then the truncated transform (Corollary~\ref{cor:ct}(a)). A lazy walk, which stays put half of the time, spreads a signal over about $\sqrt{n/2}$ samples in $n$ steps, i.e., over a time $\sqrt{n/2}/m$ that vanishes as $m$ grows, whereas $S_t^{(m)}$ spreads it over a fixed time.

This experiment uses the setting of Section~\ref{sec:numerics}, with smooth inputs of $\sigma=2$ and step events. Features at different sampling rates approach the same continuous-time features, and so agree, when the temporal shift is set in physical time. Fig.~\ref{fig:sampling} compares three temporal shifts: physical time, $S_t^{(d)}$ of Corollary~\ref{cor:ct}; a lazy walk in time with $64$ steps, as in~\cite{pan2021spatio}, matching the diffusion time of $C$ at $d_0=64$; and a scaled walk with $d^2/64$ steps, matching it at every $d$. With $S_t^{(d)}$ the error falls about like $1/d^2$, faster than the $1/d$ of Corollary~\ref{cor:ct}(b), as the registration anticipated from cancellations in the pooling, and stays below $0.2\%$ of that bound, also on two other graphs and with a twice finer reference. The fixed walk's features agree with them only near $d_0$, as the time it covers shrinks as the rate grows; from $d=256$ to $1024$ its error grows by factors of $1.23$ (smooth inputs) and $1.72$ (step events).

\section{The learning experiment}\label{app:learning}

The synthetic network has $30$ sensors of the Intel Berkeley lab at their positions~\cite{bodik2004intel}, joined by their symmetrized $4$-nearest-neighbor graph, and one reading every $31$ s for $11$ days. Sensor $v$ records the sum of its mean $c_v$, a daily cosine of amplitude $a$ shared by all sensors, the combination $\sum_{k\le6}U_{vk}z_k(t)$, where the columns of $U$ are the six eigenvectors of $\tilde P_s$ with the largest eigenvalues, and a drift $r_v(t)$ of its own; the $z_k$ and $r_v$ are independent first-order autoregressive processes with a correlation time of $66$ minutes. The means $c_v$, the amplitude $a=3.06$~\textdegree C and the correlation time, the median over the six modes in windows of $6.6$ hours, are measured on the lab's recordings. The variances of $z_k$ and $r_v$ are calibrated so that the synthetic recordings, measured in the same windows, have on average the lab's variances of the six modes and its residual standard deviation of $0.49$~\textdegree C. Measured in the same way, the synthetic modes decorrelate in about $36$ minutes, faster than the lab's six modes ($44$ to $75$ minutes): centering in these windows shortens the measured time, and no first-order process measures more than about $61$ minutes there. A given offset therefore disturbs the synthetic recordings more than it would the lab's.

A window holds $768$ readings and starts every $384$. It is kept when, with room for the offsets, it lies inside one of four groups of consecutive days ($3$, $3$, $3$ and $2$ days) and the lab's recordings, with gaps of up to $16$ minutes interpolated, hold every sensor's readings over it and at the same hours on another day of the group, which leaves $57$ windows. It is averaged into $256$ bins, and from each sensor's bins we remove the line through the first and the last bin and then the mean of the bins, so that the window is continuous on the circle of bins; the window is then scaled to unit norm. In the faulty copy of a window, $3$ sensors drawn at random replay their own readings of the same hours on another day of the group. Each sensor draws $u_v$ uniformly in $[-1,1]$, and its clock is offset by $\eta_v=u_v\eta$ minutes, rounded to readings, for $\eta=0$, $5$, $10$, $20$, $30$ and $45$. The clock-offset sheaf is given each offset $\eta_v$ and delays sensor $v$ by it, rounded to bins, around the circle of bins. Since the recordings are not periodic, as Example~\ref{ex:sensors} assumes they are, and the delays are rounded, it undoes the offsets only in part, and its accuracy also falls.

All four transforms have depth $3$, the pointwise modulus and the mean over sensors and time as readout. Graph scattering applies the diffusion wavelets of $\tilde P_s$ at each instant ($21$ coefficients). ST-GST applies the same polynomials of the spatial lazy random walk $P_s$ of Theorem~\ref{thm:lazy} and, in time, $\mu-\mu^2$ and $\mu^2-\mu^4$ of the temporal one on the cycle of bins raised to the power $1024$, which matches the diffusion time of $C$ (Appendix~\ref{app:sampling}; $73$ coefficients). Our transform applies, on the constant and on the clock-offset sheaf, the diffusion wavelets of $\tilde P_s$ times $\mu-\mu^2$ and $\mu^2-\mu^4$ of $C$, as in Section~\ref{sec:numerics} ($73$ coefficients each). Each count includes the coefficient of order zero, the mean of a centered window, which is zero and which the classifier drops. The classifier is logistic regression with an $\ell^2$ penalty, whose weight is chosen in $\{10^{-3},\dots,10^{3}\}$ by leaving out one training group at a time, on features standardized over the training windows; it is trained on three groups and tested on the fourth, in turn. The $40$ draws are of the offsets, the stale sensors, their replay days and the synthetic recordings, and each draw is used at every $\eta$ and by every method.

\end{document}